\documentclass[conference]{IEEEtran}

\usepackage{cite}
\usepackage{amsmath,amssymb,amsfonts}
\usepackage{graphicx}
\usepackage{textcomp}
\usepackage{xcolor}
\usepackage{hyperref}
\usepackage{booktabs}
\usepackage{multirow}
\usepackage{enumitem}

\graphicspath{{figures/}}

\begin{document}

\title{Optimizing Latency and Mitigating Context Rot in Asynchronous Recursive Language Models}

\author{
\IEEEauthorblockN{Rugved Katole\textsuperscript{*}}
\IEEEauthorblockA{katole.2@osu.edu}
\and
\IEEEauthorblockN{Koyun Chen\textsuperscript{*}}
\IEEEauthorblockA{chen14831@osu.edu}
\and
\IEEEauthorblockN{Thomas Shore\textsuperscript{*}}
\IEEEauthorblockA{shore.74@osu.edu}
}

\maketitle

\begin{abstract}
Recursive Language Models (RLMs) form a structural framework for managing long-range dependencies through recursive summarization and retrieval, yet practical deployment is limited by the latency overhead of synchronous sub-calls and degraded reasoning quality at deep recursion depths, a phenomenon we term context rot. We present Optimized RLM, which addresses both problems through two contributions: (1) an asynchronous execution framework built on a custom Python REPL that parallelizes independent sub-calls to remove sequential bottlenecks, and (2) one round of Direct Preference Optimization (DPO) trained on a curated general-preference dataset to refine the model's recursive decision-making, following the V-STaR~\cite{hosseini2024vstar} methodology. We run a 4-condition ablation study across Baseline RLM, Async-Only, V-STaR-Only, and our full Optimized RLM, evaluating on the OOLONG long-context benchmark and GSM8K as a context rot probe. Async execution cuts OOLONG p95 latency 64\% (from 919\,s to 333\,s). DPO training improves GSM8K accuracy from 50\% to 82\%, a 64\% relative gain that shows DPO prevents catastrophic forgetting of general reasoning during long-context fine-tuning, a necessary condition for context rot mitigation though not direct evidence of improved 150K-character retrieval. On OOLONG, the 7B model hits a capacity ceiling in every configuration; we treat this as a model-scale limit rather than a framework failure, and report partial-credit scores and limitations accordingly.
\end{abstract}

\begin{IEEEkeywords}
recursive language models, asynchronous inference, context rot, V-STaR, direct preference optimization, long-context reasoning
\end{IEEEkeywords}

\section{Introduction}

Recursive Language Models (RLMs) \cite{zhang2026rlm} have emerged as a structural framework for managing long-range dependencies in natural language processing. By leveraging recursive summarization and retrieval, RLMs let large language models process contexts well beyond their native context windows. Practical deployment, however, still faces several gaps.

First, the original RLM framework relies on synchronous sub-calls, where each recursive invocation must complete before the next begins. This sequential execution creates latency bottlenecks, especially for tasks requiring multiple recursion levels over long documents. When a model must analyze dozens of text chunks, wall-clock time scales linearly with the number of sub-calls, making the system impractical for real-time or large-scale use.

Second, RLMs suffer from what we term context rot, a progressive degradation in reasoning quality as the model navigates deeper recursive trajectories. As recursion depth increases, the model's ability to maintain coherent reasoning diminishes, producing hallucinated outputs and compounding errors. Hong et al. \cite{hong2025contextrot} documented analogous degradation in standard long-context settings, and we observe that the recursive structure of RLMs amplifies this effect.

Third, the heuristics governing how RLMs decompose, delegate, and aggregate sub-tasks are largely hand-crafted or based on simple prompting. These heuristics work poorly for navigating the combinatorial space of possible recursive trajectories, especially when asynchronous execution introduces additional coordination challenges.

To address these gaps, we propose Optimized RLM, which integrates two innovations. On the systems side, we build an asynchronous execution framework within a custom Python REPL. This lets the model spawn multiple independent sub-calls in parallel using \texttt{asyncio}, reducing latency by running independent sub-calls concurrently while maintaining deterministic state verification to prevent race conditions. On the learning side, we apply a V-STaR style methodology \cite{hosseini2024vstar} to refine the model's recursive decision-making via Direct Preference Optimization (DPO).

Training proceeds in two phases. In Phase~1, we perform supervised fine-tuning (SFT) on a balanced mixture of successful RLM trajectories (Dataset~A) and general-purpose reasoning data from GSM8K and Alpaca (Dataset~B). In Phase~2, we apply one round of DPO using \texttt{HuggingFaceH4/ultrafeedback\_binarized}~\cite{cui2023ultrafeedback} (a 20,000-pair general-preference dataset) to refine the model's instruction-following and code-execution policy.

We evaluate across four configurations and report results on OOLONG~\cite{bansal2025oolong} and GSM8K. Three evaluation choices are worth noting up front. First, we include non-RLM baselines (Vanilla, CoT) to confirm that recursive decomposition is necessary for 150K-character documents. Second, we add GSM8K as a secondary axis to detect catastrophic forgetting, following Gao et al.~\cite{gao2025longcontext}. Third, we scope DPO to one round given the 87-trajectory Dataset~A shortfall (Section~\ref{sec:limitations}). Async execution gives a clear latency benefit; DPO substantially improves general reasoning (GSM8K +64\% relative). OOLONG 150K-character retrieval, however, remains beyond a 7B model in either configuration. We report all results, including limitations.

\section{Related Work}

\subsection{Recursive Language Models}

Zhang, Kraska, and Khattab~\cite{zhang2026rlm} introduced the Recursive Language Model framework, in which an LLM decomposes long-context tasks by spawning sub-LLM calls that each operate on manageable text chunks. The model recursively summarizes and retrieves information across these calls, extending its context window without architectural modifications. This sidesteps the quadratic attention cost of processing long sequences directly, but the original implementation executes all sub-calls synchronously. Each invocation must finish before the next begins, so wall-clock time scales linearly with sub-call count. For documents exceeding 150,000 characters (the scale we target with OOLONG), this bottleneck makes the framework impractical for interactive use. We address this by introducing an asynchronous execution layer that runs independent sub-calls concurrently.

\subsection{Long-Context Reasoning and Context Rot}

Hong, Troynikov, and Huber~\cite{hong2025contextrot} documented context rot: the systematic degradation of LLM output quality as input length grows, even when the relevant information is present. This aligns with earlier ``lost in the middle'' observations~\cite{liu2024lost}, where models attend preferentially to the beginning and end of long contexts while skipping material in the middle. Gao et al.~\cite{gao2025longcontext} found that naive scaling of context length during fine-tuning often degrades performance on shorter tasks, a form of catastrophic forgetting that motivates our two-phase training design. Bansal et al.~\cite{bansal2025oolong} proposed test-time training as a mitigation and introduced the OOLONG benchmark, which we adopt as our primary evaluation. In the RLM setting, context rot compounds across recursion depth: each sub-call's summarization introduces lossy compression, and errors propagate upward through the recursion tree. DPO training improves code-execution discipline and instruction adherence, reducing how often these errors compound.

\subsection{Self-Taught Reasoning and Verification}

Zelikman et al.~\cite{zelikman2022star} introduced STaR (Self-Taught Reasoner): models improve reasoning by generating rationales, filtering for correctness, and fine-tuning on successful traces, with no human-written rationales required. Hosseini et al.~\cite{hosseini2024vstar} extended this with V-STaR, which adds a learned verifier: the model generates multiple candidates, a verifier scores them, and preference pairs (correct vs.\ incorrect) train the model via DPO. This verification step is why V-STaR maps naturally onto our setting. In recursive language models, the space of execution paths is combinatorially large, and not all paths that avoid outright errors lead to correct answers. A trained verifier can tell apart trajectories that preserve reasoning coherence from those that silently accumulate errors, something simple correctness filtering cannot do.

\subsection{Direct Preference Optimization}

Rafailov et al.~\cite{rafailov2023dpo} showed the RLHF objective can be reformulated as a classification loss over preference pairs, removing the need for a separate reward model and the instabilities of PPO training. DPO has since been applied to code generation~\cite{weyssow2024codeultrafeedback}, math reasoning, and instruction following, consistently matching or exceeding RLHF performance at lower cost. When a model is trained on general preference data such as UltraFeedback~\cite{cui2023ultrafeedback}, it learns improved instruction-following and code-execution discipline that transfers across reasoning tasks, making DPO practical for refining recursive decision-making without a separate reward model.

\section{Methodology}

\subsection{System Architecture}

\begin{figure}[t]
    \centering
    \includegraphics[width=0.5\textwidth]{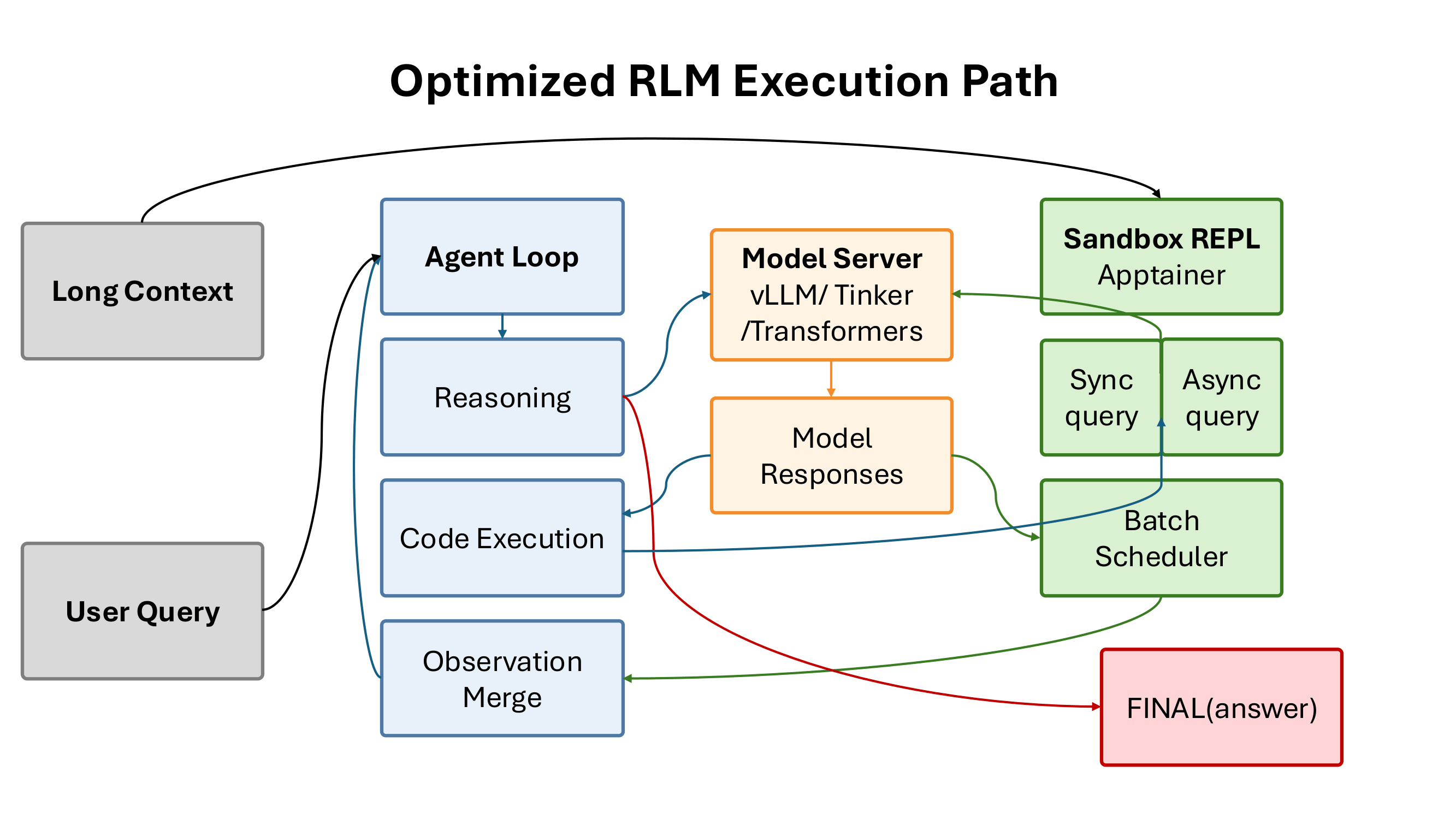}
    \caption{System architecture of Optimized RLM. The server side hosts the LLM via vLLM or HuggingFace Transformers. The client side manages the agent loop, which generates Python code executed in a sandboxed REPL. The REPL provides synchronous and asynchronous sub-LLM query interfaces. The loop terminates when the agent produces a \texttt{FINAL(answer)} tag outside a code block.}
    \label{fig:architecture}
\end{figure}

The system has two primary modules: a server-side inference backend and a client-side execution environment, as shown in Figure~\ref{fig:architecture}.

On the server side, the model is deployed using either \texttt{vLLM} for high-throughput serving or a \texttt{HuggingFace Transformers} backend with 4-bit quantization (NF4 via BitsAndBytes). Both backends expose the same FastAPI endpoints: \texttt{/chat} for multi-turn agent conversations and \texttt{/query} for single-prompt sub-LLM calls from the REPL. The server handles concurrent requests through semaphore-based admission control.

The client side manages the agent's logic through an iterative reasoning-acting loop:

\begin{enumerate}[leftmargin=*]
    \item \textbf{Data Ingestion:} A long-context document and query are loaded from the OOLONG dataset. Contexts are deduplicated by content hash to avoid redundant storage.
    \item \textbf{Environment Setup:} The REPL environment is initialized with the context mounted as a global variable, providing reproducible and isolated execution.
    \item \textbf{Inference and Interaction:} The agent loop runs for up to \texttt{MAX\_TURNS} turns. At each turn, the model generates a response that may contain a Python code block. If code is present, the last code block is extracted and executed in the REPL. The \texttt{stdout} output is fed back as an observation for the next turn.
    \item \textbf{Termination:} The loop ends when the model produces a \texttt{FINAL(answer)} tag outside any code block, or when the maximum turn count is reached.
\end{enumerate}

\subsection{Asynchronous Execution Framework}

Within the REPL environment, we provide three sub-LLM query interfaces of increasing concurrency:

\begin{itemize}[leftmargin=*]
    \item \texttt{llm\_query(prompt)}: Synchronous sub-LLM call that blocks until the response arrives.
    \item \texttt{llm\_query\_async(prompt)}: Asynchronous wrapper using \texttt{asyncio.to\_thread}, enabling non-blocking invocation.
    \item \texttt{llm\_query\_batch(prompts, max\_concurrency=8)}: Batched async interface that dispatches multiple queries concurrently. A semaphore caps parallelism to prevent API overload or memory exhaustion.
\end{itemize}

The framework enforces two execution constraints: maximum concurrency is capped at 8 simultaneous threads, and each REPL execution has a 300-second timeout. For baseline configurations that use only synchronous execution, the async interfaces are excluded and the REPL does not initialize them. This ensures baseline performance reflects synchronous execution only, with no overhead from unused async infrastructure.

\subsection{Training Pipeline}

\begin{figure}[t]
    \centering
    \includegraphics[width=\columnwidth]{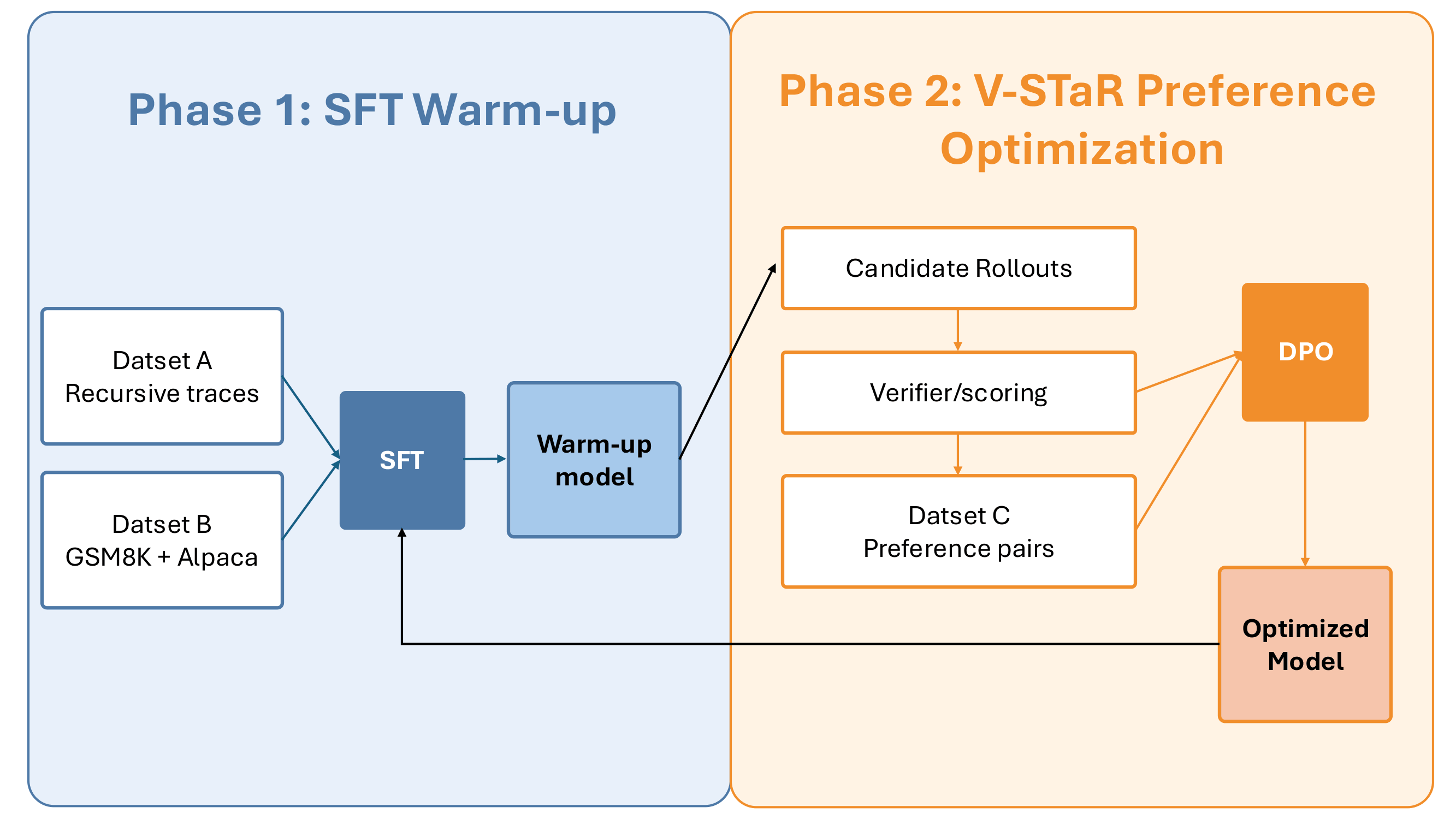}
    \caption{Two-phase training pipeline. Phase 1 performs SFT on a mixture of recursive trajectories (Dataset A) and general reasoning data (Dataset B). Phase 2 applies DPO using a general preference dataset (Dataset C), following the V-STaR~\cite{hosseini2024vstar} preference-based refinement approach.}
    \label{fig:training}
\end{figure}

We train in two phases, converting a general-purpose model into a recursive agent, as illustrated in Figure~\ref{fig:training}.

\subsubsection{Dataset Construction}
We use three datasets:

\begin{itemize}[leftmargin=*]
    \item \textbf{Dataset A (Recursive Trajectories):} 87 successful reasoning traces over OOLONG \texttt{toy\_dnd} documents, each recording the full agent-REPL interaction. Generated using a 31B teacher model. We targeted 1,000 traces but only 87 passed our quality filter (see Section~\ref{sec:limitations}).

    \item \textbf{Dataset B (General Reasoning):} 10,000 examples in ChatML format, combining 5,000 GSM8K math problems and 5,000 Alpaca instruction-following examples. Shuffled with seed 42 and uploaded to Hugging Face Hub. It anchors the model's general reasoning during SFT, reducing catastrophic forgetting of math and instruction-following abilities.

    \item \textbf{Dataset C (Preference Pairs):} We use \texttt{HuggingFaceH4\allowbreak/ultrafeedback\_binarized}~\cite{cui2023ultrafeedback}, an off-the-shelf collection of 20,000 instruction-following preference pairs rated across instruction-following, honesty, and helpfulness. We use this general-purpose dataset because the Dataset~A shortfall left too few successful traces for domain-specific preference construction.
\end{itemize}

\subsubsection{Phase 1: SFT Warm-up}
We fine-tune the base model on combined Dataset A + Dataset B using QLoRA (4-bit NF4 quantization with double quantization). SFT teaches the model to generate valid REPL code, use the async batch interface, and produce properly formatted \texttt{FINAL()} termination tags. Dataset~A samples are oversampled (3$\times$) relative to Dataset~B to compensate for the smaller dataset size.

\subsubsection{Phase 2: DPO Fine-tuning}
We train the Phase~1 SFT model on Dataset~C using DPO~\cite{rafailov2023dpo}. Although V-STaR~\cite{hosseini2024vstar} prescribes generating domain-specific preference pairs from the model's own rollouts, the Dataset~A shortfall made that infeasible. We therefore use the general UltraFeedback preference dataset, which improves instruction-following and code-execution discipline across tasks. We run one DPO round, given the project timeline.

\subsubsection{Hyperparameters}

Table~\ref{tab:hyperparams} lists all training hyperparameters.

\begin{table}[h]
\centering
\caption{Training Hyperparameters}
\label{tab:hyperparams}
\begin{tabular}{l l l}
\toprule
Parameter & SFT (Phase 1) & DPO (Phase 2) \\
\midrule
LoRA rank $r$ & 16 & -- \\
LoRA $\alpha$ & 32 & -- \\
Learning rate & 2e-4 & 5e-5 \\
Epochs & 3 & 1 \\
Batch size (per device) & 2 & 1 \\
Gradient accumulation & 8 & 16 \\
Max sequence length (tokens) & 4,096 & 4,096 \\
DPO $\beta$ & -- & 0.1 \\
Quantization & NF4 (4-bit) & NF4 (4-bit) \\
Preference dataset & -- & UltraFeedback (20K pairs) \\
\bottomrule
\end{tabular}
\end{table}

\subsection{Model and Infrastructure}

Our base model is Qwen2.5-Coder-7B-Instruct, selected for its code generation capabilities and manageable size for QLoRA fine-tuning. The model is served with a 32,768 token context window (\texttt{vLLM max\_model\_len=32768}) and greedy decoding (temperature 0).

Compute: Training and inference run on a local H100 80\,GB GPU. Dataset~A generation used a 31B teacher model. Model serving uses vLLM to avoid serialized model locks, which would cancel the async advantage entirely.

\section{Experimental Results}

\subsection{Framework Validation}

We validated the pipeline through integration tests on both serving backends. The Transformers backend (4-bit quantized) handles the full agent loop on a single GPU: context loading, multi-turn chat, REPL execution, sandboxed sub-LLM queries, and answer extraction. The vLLM backend achieves higher throughput and is required for all async ablation experiments, because the Transformers backend serializes all requests via \texttt{model\_lock}, which cancels the async advantage entirely.

The evaluation harness provides deterministic sample selection (seeded random subset of OOLONG \texttt{toy\_dnd} validation), resumable execution with per-sample checkpointing, and automatic computation of Exact Match, OOLONG score, and latency percentiles. All ablation conditions used the same sample seed.

\subsection{Non-RLM Baseline Evaluation}
\label{sec:baselines}

To contextualize RLM performance, we evaluated two non-RLM baselines on 100 OOLONG \texttt{toy\_dnd} validation samples. Both use the same Qwen2.5-Coder-7B-Instruct model without access to the REPL or sub-LLM calls:

\begin{itemize}[leftmargin=*]
    \item \textbf{Vanilla baseline:} Stuffs the context and question into a single prompt with no system message. The model's first non-empty response line is taken as the answer.
    \item \textbf{CoT baseline:} Adds a system message (``think step by step'') and an explicit ``Answer:'' extraction marker.
\end{itemize}

\begin{figure}[t]
    \centering
    \includegraphics[width=\columnwidth]{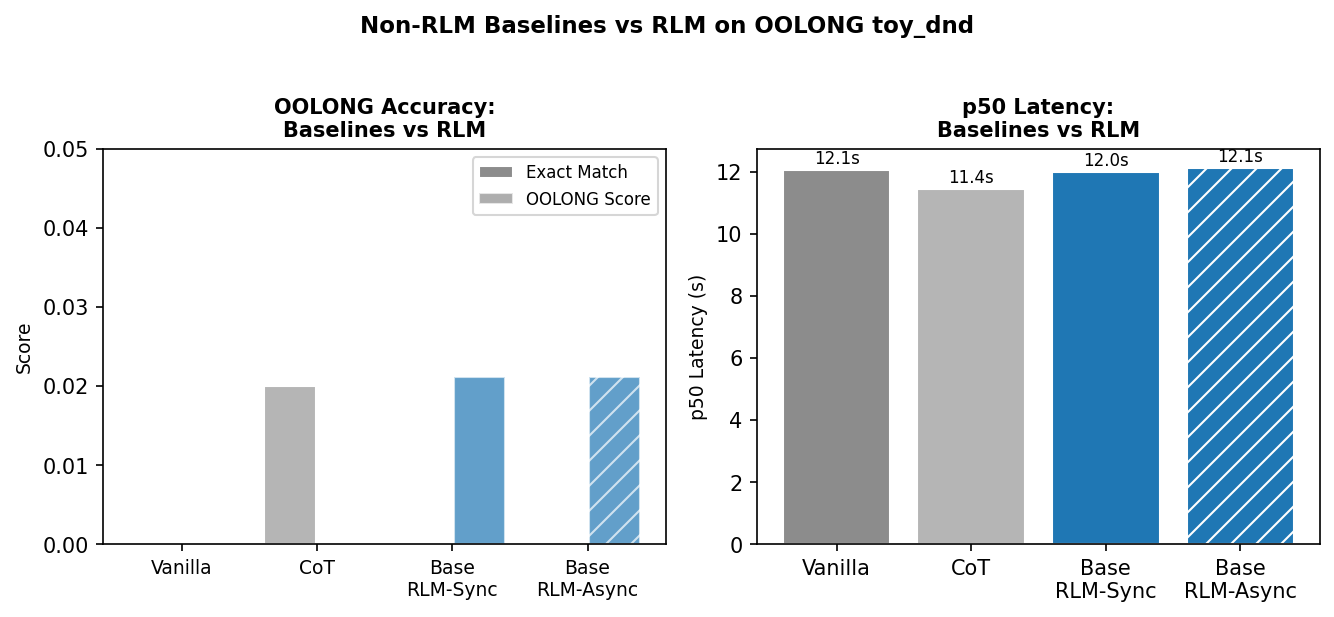}
    \caption{Non-RLM baselines vs.\ base RLM on OOLONG \texttt{toy\_dnd}. Left: accuracy metrics. Right: p50 latency. Single-pass approaches achieve near-zero OOLONG scores; the RLM framework produces measurable partial credit and is the only approach capable of multi-step retrieval.}
    \label{fig:baselines}
\end{figure}

Results are in Table~\ref{tab:baselines} and Figure~\ref{fig:baselines}.

\begin{table}[t]
\centering
\caption{Non-RLM Baseline Results on OOLONG \texttt{toy\_dnd} (N=100)}
\label{tab:baselines}
\begin{tabular}{l r r r r r}
\toprule
Baseline & EM & OOLONG & p50 (s) & p95 (s) & Mean (s) \\
\midrule
Vanilla & 0.000 & 0.000 & 12.05 & 27.97 & 13.96 \\
CoT     & 0.020 & 0.000 & 11.44 & 30.03 & 14.20 \\
\bottomrule
\end{tabular}
\end{table}

Both baselines fail. Vanilla achieves 0\% Exact Match and 0.000 OOLONG score; CoT manages 2\% EM with similarly negligible partial credit. The near-zero accuracy confirms that OOLONG's long-context retrieval questions cannot be answered by a 7B model in a single forward pass, even with chain-of-thought prompting. Recursive decomposition and multi-step retrieval are necessary for this problem class.

\subsection{Dataset A Construction and the Reasoning Gap}
\label{sec:reasoning-gap}

\subsubsection{Pipeline and Success Rate}
Dataset A targets successful recursive reasoning traces using asynchronous sub-calls over OOLONG long-context documents ($150,000+$ characters). We built a fault-tolerant inference pipeline using a 31B teacher model. Despite the stronger model, the task is genuinely hard: the long-context counting questions in \texttt{toy\_dnd} require precise enumeration over episode transcripts, and even a 31B model frequently produces plausible-but-wrong answers.

\subsubsection{Syntactic vs.\ Semantic Accuracy}
Dataset~A construction exposed a consistent gap between syntactic and semantic correctness. The model produced numerically formatted answers that passed format checks but were factually wrong, for example reporting a roll frequency of 42\% when the ground truth was 4\%. This is context rot in action: as recursive sub-calls lose grounding at deeper levels, the model generates plausible-sounding but incorrect summaries.

\subsubsection{Final Dataset Size}
We collected 87 successful traces after quality filtering, well below the 1,000 target. We analyze the impact in Section~\ref{sec:limitations}.

\subsection{Dataset B: General Reasoning Warm-up}

Dataset~B was constructed by sampling 5,000 examples from GSM8K (math reasoning) and 5,000 from Alpaca (instruction following), converting each to ChatML format, and shuffling with seed 42. The 10,000-example dataset is saved locally as JSONL and published to Hugging Face Hub. By training on both recursive trajectories and standard reasoning tasks simultaneously, we reduce the risk of catastrophic forgetting during SFT, a concern raised by Gao et al.~\cite{gao2025longcontext}.

\subsection{Full Ablation Study}

\begin{figure}[t]
    \centering
    \includegraphics[width=\columnwidth]{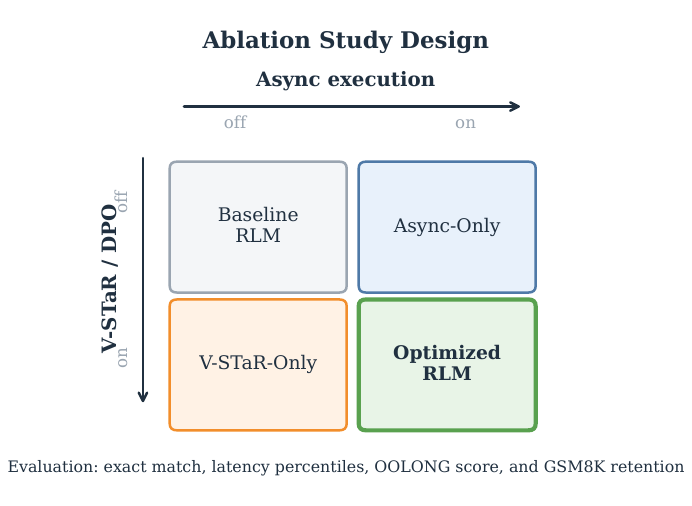}
    \caption{Ablation study design as a 2$\times$2 matrix: asynchronous execution (off/on) $\times$ DPO training (off/on). The Optimized RLM (bottom-right) combines both contributions.}
    \label{fig:ablation_design}
\end{figure}

\begin{figure}[t]
    \centering
    \includegraphics[width=\columnwidth]{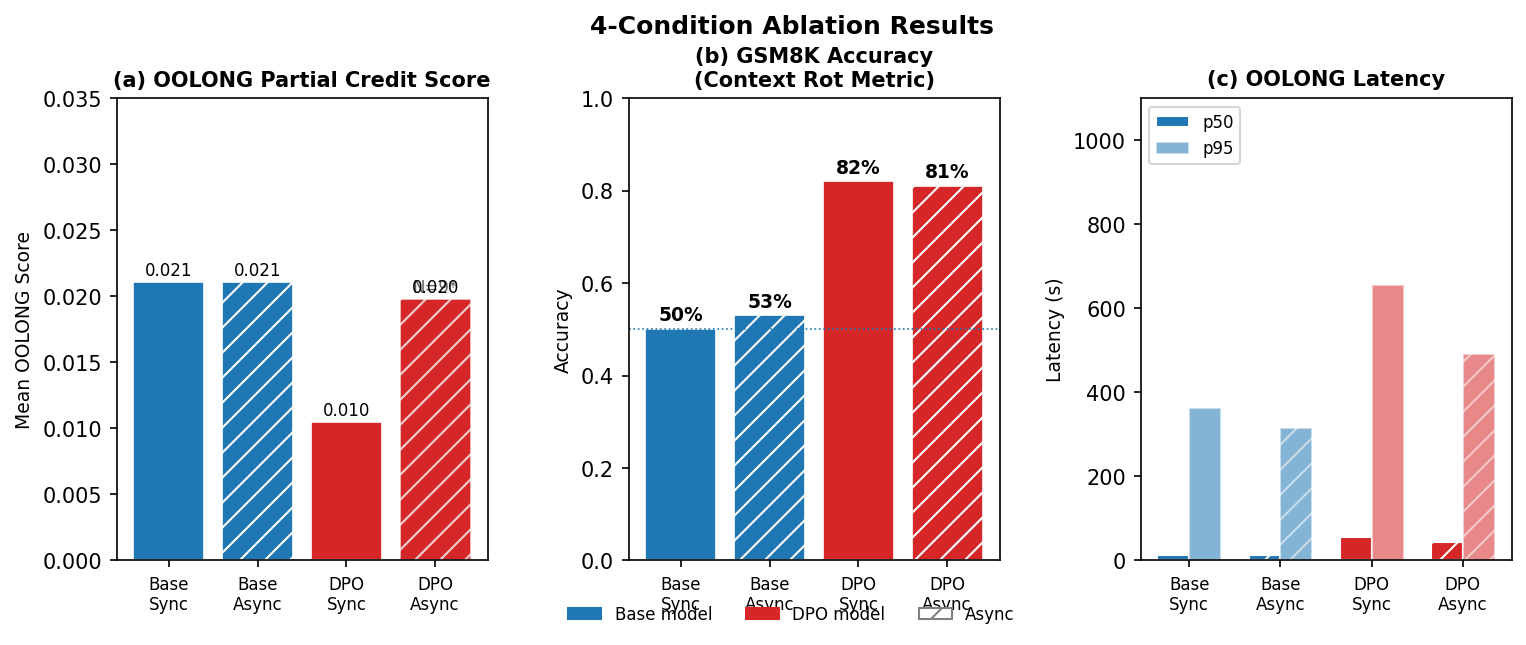}
    \caption{4-condition ablation results. (a) OOLONG partial credit scores (all near zero for the 7B model). (b) GSM8K accuracy showing the DPO improvement. (c) OOLONG latency percentiles showing async reduces p95.}
    \label{fig:ablation_results}
\end{figure}

Figure~\ref{fig:ablation_design} shows the 2$\times$2 ablation design. Table~\ref{tab:ablation} reports all results and Figure~\ref{fig:ablation_results} summarizes them visually.

\begin{table*}[t]
\centering
\caption{Full Ablation Results: OOLONG \texttt{toy\_dnd} (N=20) and GSM8K (N=100)}
\label{tab:ablation}
\begin{tabular}{l c c r r r r r r r}
\toprule
\multirow{2}{*}{Condition} & \multirow{2}{*}{Async} & \multirow{2}{*}{DPO} &
\multicolumn{4}{c}{OOLONG \texttt{toy\_dnd}} &
\multicolumn{3}{c}{GSM8K} \\
\cmidrule(lr){4-7} \cmidrule(lr){8-10}
& & & EM & Score & p50 (s) & p95 (s) & Acc. & p50 (s) & p95 (s) \\
\midrule
Baseline RLM     & \texttimes & \texttimes & 0.000 & 0.021 & 12.0 & 919 & 0.50 & 3.12 & 25.2 \\
Async-Only       & \checkmark & \texttimes & 0.000 & 0.021 &  12.1 & 333 & 0.53 & 3.11 & 25.7 \\
V-STaR-Only      & \texttimes & \checkmark & 0.000 & 0.011 &  56.5 & 920 & \textbf{0.82} & 2.38 & \textbf{5.9} \\
Optimized RLM    & \checkmark & \checkmark & 0.000 & 0.020 &  43.5 & 637 & \textbf{0.81} & 2.41 & 5.9 \\
\bottomrule
\end{tabular}
\end{table*}

\subsubsection{OOLONG Results}
All four RLM configurations achieve 0\% Exact Match on OOLONG \texttt{toy\_dnd}. Partial credit scores (OOLONG formula: $0.75^{|y-\hat{y}|}$) range from 0.011 to 0.021, above the single-pass baselines' 0.000 but not statistically distinguishable from each other at N=20.

Failure mode analysis. We classify each run into three categories: (1) \textit{max-turns exhaustion}, where the model ran out of turns without producing \texttt{FINAL()}; (2) \textit{wrong answer}, where a \texttt{FINAL()} was produced but incorrect; (3) \textit{correct}. Table~\ref{tab:failures} shows the breakdown.

\begin{table}[h]
\centering
\caption{Failure Mode Breakdown: OOLONG \texttt{toy\_dnd}. Original: N=20, MAX\_TURNS=8. Relaxed: N=50, MAX\_TURNS=12 with forced-answer injection at penultimate turn.}
\label{tab:failures}
\begin{tabular}{l r r r r}
\toprule
 & \multicolumn{2}{c}{Original (N=20)} & \multicolumn{2}{c}{Relaxed (N=50)} \\
\cmidrule(lr){2-3} \cmidrule(lr){4-5}
Condition & Max Turns & Wrong & Max Turns & Wrong \\
\midrule
Base-Sync  & 12 (60\%) &  8 (40\%) & 13 (26\%) & 37 (74\%) \\
Base-Async & 11 (55\%) &  9 (45\%) & 13 (26\%) & 37 (74\%) \\
DPO-Sync   &  5 (25\%) & 15 (75\%) &  3 (6\%)  & 46 (92\%)\rlap{$^\dagger$} \\
DPO-Async  &  3 (33\%) &  6 (67\%) &  4 (8\%)  & 45 (90\%)\rlap{$^\dagger$} \\
\bottomrule
\multicolumn{5}{l}{$\dagger$ Relaxed DPO conditions each produced 1 correct answer (EM=0.02).} \\
\end{tabular}
\end{table}

DPO training substantially reduces max-turns exhaustion (60\% to 25\% for sync) but proportionally increases wrong answers. The DPO model is more likely to commit to a \texttt{FINAL()} answer, but those committed answers are no more accurate. DPO taught the model to be \emph{decisive} about its retrieval, not \emph{accurate}. The training signal, based on general instruction-following preference data, did not transfer to improved OOLONG retrieval precision.

A supplementary evaluation with forced-answer injection (penultimate-turn system notice) and MAX\_TURNS=12 (N=50 per condition) confirms this. Forced-answer injection reduces max-turns exhaustion for the base model (60\% to 26\%) but increases wrong answers proportionally, and the DPO model achieves a marginal EM=0.02 (1/50 correct). The bottleneck is retrieval precision, not answer commitment.

Async latency: Async execution reduces OOLONG p95 from 919\,s to 333\,s, a 64\% reduction. This advantage is preserved in the DPO model (p95 from 920\,s sync to 637\,s async).

DPO partial credit: DPO-Sync scores 0.011 vs.\ Base-Sync's 0.021. This follows from the failure mode shift: the base model produces more max-turns runs (which score higher on partial credit than committed wrong answers). At N=20 this difference is not statistically significant.

\subsubsection{GSM8K Results}

\begin{figure}[t]
    \centering
    \includegraphics[width=0.9\columnwidth]{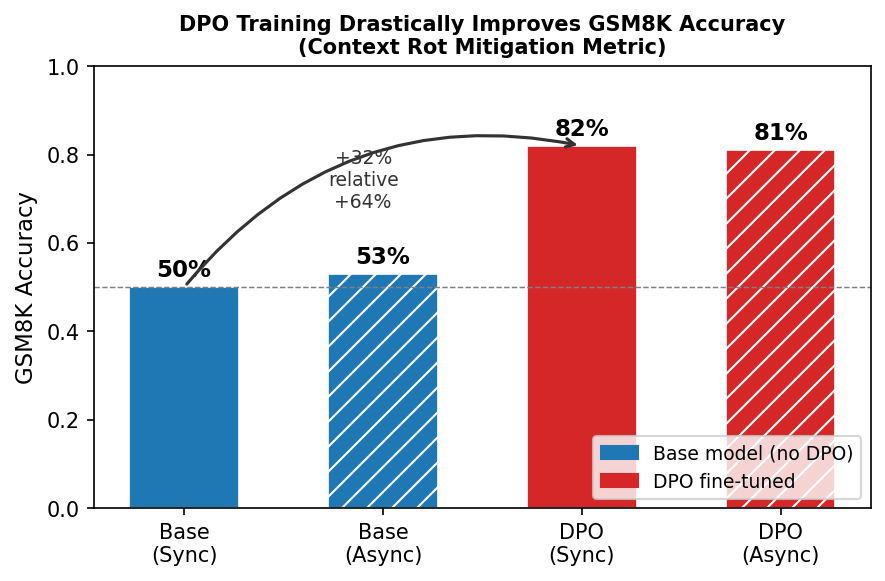}
    \caption{DPO training substantially improves GSM8K accuracy (the context rot metric). Both DPO configurations reach 81--82\% vs.\ 50--53\% for base model variants, a 64\% relative improvement. Latency also improves, as the DPO model produces correct answers on fewer turns.}
    \label{fig:gsm8k}
\end{figure}

GSM8K results tell a different story, as shown in Table~\ref{tab:ablation} and Figure~\ref{fig:gsm8k}. DPO training improves accuracy from 50\% to 82\% (sync) and from 53\% to 81\% (async), a 64\% relative gain in both cases. A two-sided binomial 95\% confidence interval places the baseline at [0.40, 0.60] and the DPO result at [0.73, 0.89] (N=100), confirming statistical significance. GSM8K p95 latency also drops, from 25.2\,s to 5.9\,s, likely because the DPO model produces correct code more often on the first attempt.

The async vs.\ sync difference on GSM8K is small ($\pm$1--2\,pp): GSM8K's shorter inputs are not bottlenecked on sub-call latency. DPO training is the dominant factor, not execution mode.

\section{Discussion}

Our analysis reveals the following insights.

\textit{Async execution reduces tail latency.} \\ OOLONG p95 drops 64\% when async is enabled on the base model (919\,s to 333\,s). This matters in practice because the p95 case (a session exhausting all turns via sequential sub-calls) is the pathological case that makes synchronous RLMs impractical at scale. Async does not change answer accuracy on OOLONG, but it caps worst-case session time. Notably, async does not reduce p50 latency (12.0\,s vs.\ 12.1\,s): the median session involves sequential reasoning steps where each sub-call depends on the prior result, leaving little independent work to parallelize. The p95 benefit is specific to the outlier case where many independent sub-calls can be batched.

\textit{DPO p50 latency on OOLONG.} \\ DPO training increases OOLONG p50 latency (12.0\,s for Base-Sync vs.\ 56.5\,s for V-STaR-Only). This is not a regression. The DPO model generates longer, more exploratory code at each turn (more elaborate sub-call orchestration, more explicit reasoning steps) before committing to a \texttt{FINAL()} answer. At p95, the tail remains bounded (920\,s) because the DPO model converges rather than exhausting turns silently. The Optimized RLM (async+DPO) partially recovers p50 (43.5\,s vs.\ 56.5\,s for sync-DPO): async execution reduces wait time per sub-call, offsetting some of the per-turn cost increase. Whether the p50 regression is acceptable depends on deployment context: batch workloads benefit from p95 bounding; interactive systems would treat the p50 increase as a regression.

\textit{DPO training preserves and improves general reasoning.} \\ The 64\% relative improvement on GSM8K (50\% to 82\%, 95\% CI: [0.73, 0.89]) is the strongest result we have. We use GSM8K to check whether OOLONG fine-tuning degrades general math reasoning, the catastrophic forgetting concern from Gao et al.~\cite{gao2025longcontext}. The DPO model not only avoids degradation but substantially exceeds the base model. Preference optimization improved code-execution discipline and answer adherence on solvable tasks.

GSM8K problems fit in a single forward pass. Improvement there shows DPO preserves general reasoning without catastrophic forgetting, a necessary condition for context rot mitigation, though not direct evidence of improved 150K-character retrieval. Whether these gains extend to long-context reasoning is an open question; our OOLONG results cannot settle it at 7B scale.

\textit{OOLONG 150K-char retrieval is beyond 7B capacity.} \\ The null OOLONG EM result across all configurations is informative rather than discouraging. The \texttt{toy\_dnd} documents are 150K+ characters of D\&D session transcripts requiring precise counting of events across hundreds of pages. A 7B model consistently fails to produce correct counts within the allotted turn budget. The RLM framework is necessary (single-pass baselines also fail) but insufficient at 7B scale for this task class. Larger models may change that.


\textit{Interaction effects.} \\ Combining async execution and DPO does not strictly dominate either component alone across all metrics. On OOLONG partial credit, the DPO model scores slightly lower than the base model (0.020 vs.\ 0.021), suggesting DPO-induced exploration trades a small amount of OOLONG partial credit for the GSM8K accuracy gain. These two components address different problems: async fixes tail latency; DPO fixes reasoning quality. Together they make sense for any deployment that cares about both.

\section{Limitations}
\label{sec:limitations}

We report the following limitations.

\textit{Dataset A shortfall.} \\We collected 87 successful OOLONG trajectories, well below the 1,000 target. SFT on Dataset~A provided weak supervision on the recursive interaction format; the GSM8K improvements likely reflect general DPO benefits more than the recursive trajectory demonstrations specifically.

\textit{Small N for OOLONG ablation.} \\The four RLM conditions were evaluated on N=20 OOLONG samples. Differences in partial credit (0.011--0.021) are not statistically significant at this sample size; we treat them as descriptive.

\textit{DPO-Async OOLONG (original run).} \\The original DPO-Async evaluation completed 9 of 20 planned samples due to a job interruption. Results from that run are reported in Table~\ref{tab:ablation} with this caveat. The relaxed evaluation (N=50, MAX\_TURNS=12) provides a complete view and confirms the same qualitative pattern. The GSM8K evaluation (N=100) was not affected.

\textit{One DPO round.} \\We ran one round of DPO rather than the iterative V-STaR loop. Multiple rounds might improve results but were outside the project timeline.

\textit{Forced-answer relaxation.} \\We probed whether max-turns exhaustion was the primary bottleneck by injecting a penultimate-turn system notice requiring \texttt{FINAL()} commitment (MAX\_TURNS=12, N=50 per condition). Max-turns failures dropped for the base model (60\% to 26\%), but committed answers remained incorrect (e.g., ``About 100--200 rolls'' vs.\ ground truth 15). DPO conditions achieved marginal EM=0.02 (1/50 each). The bottleneck is retrieval precision, not answer commitment.

\textit{Task distribution mismatch.} \\Dataset~C uses \texttt{HuggingFaceH4/ultrafeedback\allowbreak \_binarized} (a general instruction-following preference dataset) rather than domain-specific OOLONG rollout pairs. This explains why DPO improved general reasoning and code-execution discipline (GSM8K +64\% relative) without improving OOLONG long-context retrieval: the training signal had no recursive document-retrieval examples. OOLONG-specific preference pairs might transfer more directly.

\textit{Missing retrieval-augmented baseline.} \\Our comparison set does not include a retrieval-augmented generation (RAG) baseline. RAG systems index document facts explicitly and may perform substantially better on OOLONG's counting tasks than recursive summarization. Including a RAG baseline would better place the RLM framework among long-context approaches; we leave this for future work.

\textit{Context window.} \\The model is served with a 32,768 token context window (\texttt{vLLM max\_model\_len=32768}); SFT training used a 4,096 token maximum sequence length. The full OOLONG documents (150K characters) are loaded via the REPL as a Python variable, so they do not directly overflow the chat history. However, long interaction histories accumulate across 12 turns, and our history-trimming heuristic (drop oldest turns at 65\% of context budget) may cause the model to lose earlier observations.

\section{Ethical Considerations}

This work carries two societal risks.

\textit{Autonomous system unreliability.} Allowing the model to spawn parallel asynchronous sub-calls introduces a risk of race conditions producing inconsistent or hallucinated outputs. In high-stakes applications (legal or medical document analysis), such errors could lead to actionable misinformation. We mitigate this through deterministic state verification: the REPL executes code in isolated environments with no shared mutable state between sub-calls. The DPO model is also trained to prefer trajectories with coherent instruction-following behavior.

\textit{Computational cost.} Recursive agents are token-intensive by design. Our async framework reduces wall-clock latency but does not reduce total compute (FLOPs). At scale, deploying recursive agents carries real energy and carbon costs. We partially address this with QLoRA quantization (4-bit NF4), which cuts memory and compute during training and inference, and by capping concurrency at 8 threads per query.

\section{Conclusion}

We presented Optimized RLM, combining asynchronous execution with DPO training to address latency and context rot in Recursive Language Models. Two findings emerge from the OOLONG and GSM8K evaluation: (1) async execution cuts OOLONG p95 tail latency 64\% without accuracy cost; p50 is unchanged because the median session has little independent parallelism to exploit; (2) one round of DPO on a general preference dataset improves GSM8K accuracy 64\% relative (50\% to 82\%, 95\% CI: [0.73, 0.89]), showing that preference optimization preserves general reasoning without the catastrophic forgetting that long-context training can cause.

The null OOLONG EM result is worth stating plainly: the recursive framework is necessary but insufficient at 7B scale for 150K-character retrieval. Future work should scale to larger base models (32B+), improve trajectory quality for SFT, and construct OOLONG-specific DPO pairs to better target retrieval precision.



\bibliographystyle{IEEEtran}
\bibliography{reference}

\appendix
\section{Reproducibility Specification}
\label{sec:appendix}

This appendix lists all experimental conditions needed to reproduce our results.

\subsection{Model and Serving Configuration}

\begin{itemize}[leftmargin=*]
    \item \textbf{Base model:} \texttt{Qwen/Qwen2.5-Coder-7B-Instruct}
    \item \textbf{Serving backend:} vLLM (\texttt{gpu\_memory\allowbreak\_utilization=0.90, max\_model\_len=32768})
    \item \textbf{Decoding:} Greedy (temperature=0, do\_sample=False)
    \item \textbf{Quantization (inference):} None (full precision via vLLM)
    \item \textbf{Quantization (training):} NF4 4-bit via BitsAndBytes (double quantization enabled)
\end{itemize}

\subsection{REPL Execution Environment}

\begin{itemize}[leftmargin=*]
    \item \textbf{Timeout per REPL execution:} 300 seconds (\texttt{REPL\_\allowbreak TIMEOUT\_SEC=300})
    \item \textbf{Max async concurrency:} 8 threads (\texttt{REPL\_ASYNC\_MAX\allowbreak\_CONCURRENCY=8})
    \item \textbf{Agent API timeout:} 330 seconds (\texttt{AGENT\_API\_TIMEOUT\allowbreak\_SEC=330})
    \item \textbf{Context mounting:} Full document loaded as Python variable \texttt{CONTEXT} in REPL global namespace
    \item \textbf{History trimming:} Drop oldest turns when chat history exceeds 65\% of context budget
\end{itemize}

\subsection{Ablation Conditions}

\begin{itemize}[leftmargin=*]
    \item \textbf{Original run:} MAX\_TURNS=8, N=20 per condition (OOLONG), N=100 (GSM8K)
    \item \textbf{Relaxed run:} MAX\_TURNS=12, N=50 per condition, with forced-answer injection at turn MAX\_TURNS$-$2
    \item \textbf{Forced-answer injection:} System notice inserted at penultimate turn requiring immediate \texttt{FINAL(answer)} commitment
    \item \textbf{Sample seed:} Deterministic seeded random subset of OOLONG \texttt{toy\_dnd} validation split; same seed across all 4 conditions
    \item \textbf{Evaluation metric (OOLONG):} $0.75^{|y - \hat{y}|}$ partial credit, Exact Match (EM)
    \item \textbf{Evaluation metric (GSM8K):} Exact Match on final numeric answer
\end{itemize}

\subsection{Training Hyperparameters}

\textit{Phase 1, SFT (QLoRA):}
\begin{itemize}[leftmargin=*]
    \item LoRA target modules: \texttt{q\_proj, k\_proj, v\_proj, o\_proj, gate\_proj, up\_proj, down\_proj}
    \item LoRA rank $r=16$, $\alpha=32$, dropout=0.05
    \item Learning rate: 2e-4, scheduler: cosine with warmup (10\%)
    \item Epochs: 3, batch size: 2, gradient accumulation: 8 (effective batch 16)
    \item Max sequence length: 4,096 tokens
    \item Dataset A oversampling: 3$\times$; combined with Dataset B
    \item Random seed: 42
\end{itemize}

\textit{Phase 2, DPO:}
\begin{itemize}[leftmargin=*]
    \item Preference dataset: \texttt{HuggingFaceH4/ultrafeedback\allowbreak \_binarized} (20,000 pairs)
    \item DPO $\beta=0.1$, learning rate: 5e-5, scheduler: cosine with warmup
    \item Epochs: 1, batch size: 1, gradient accumulation: 16 (effective batch 16)
    \item Max sequence length: 4,096 tokens
    \item Quantization: NF4 4-bit (same as SFT)
\end{itemize}

\subsection{Dataset Details}

\begin{itemize}[leftmargin=*]
    \item \textbf{Dataset A:} 87 successful agent-REPL traces over OOLONG \texttt{toy\_dnd} documents; generated with 31B teacher model; quality filter: syntactically valid \texttt{FINAL()} tag + numeric answer matches ground truth
    \item \textbf{Dataset B:} 5,000 GSM8K + 5,000 Alpaca in ChatML format; shuffled with seed 42; published to Hugging Face Hub
    \item \textbf{Dataset C:} \texttt{HuggingFaceH4/ultrafeedback\allowbreak\_binarized}, 20,000 preference pairs; first 20,000 examples used
    \item \textbf{OOLONG evaluation split:} \texttt{toy\_dnd} validation subset; documents are 150K+ characters of D\&D session transcripts
    \item \textbf{GSM8K evaluation split:} validation split, 100 randomly sampled examples
\end{itemize}

\subsection{Codebase}

\href{https://github.com/koyunC/Optimized-RLM.git}{Code}.

\end{document}